\pdfoutput=1
\documentclass[letterpaper]{article} % DO NOT CHANGE THIS
\usepackage{aaai2027}
\usepackage[hyphens]{url}  % DO NOT CHANGE THIS
\usepackage{graphicx} % DO NOT CHANGE THIS
\usepackage{natbib}  % DO NOT CHANGE THIS AND DO NOT ADD ANY OPTIONS TO IT
\usepackage{caption} % DO NOT CHANGE THIS AND DO NOT ADD ANY OPTIONS TO IT
\usepackage{amsmath}
\usepackage{amssymb}
\usepackage{subcaption}
\usepackage{multirow}
\usepackage{array}
\usepackage{booktabs}

\title{FreqRoute: Frequency-Guided Low-Rank Adaptation for Fine-Grained Remote Sensing Vision-Language Understanding}

\author{
    Jiahao Li\textsuperscript{\rm 1}\equalcontrib,
    Xiaohe Li\textsuperscript{\rm 1}\equalcontrib,
    Jie Huang\textsuperscript{\rm 1},
    Kaixin Zhang\textsuperscript{\rm 1},
    Junhao Fan\textsuperscript{\rm 1},\\
    Yiru Wang\textsuperscript{\rm 1},
    Yuqiang Fang\textsuperscript{\rm 2},
    Hong Wang\textsuperscript{\rm 1}\corresponding,
    Zide Fan\textsuperscript{\rm 1}\corresponding
}

\affiliations{
    \textsuperscript{\rm 1}Aerospace Information Research Institute,
    Chinese Academy of Sciences, Beijing, China\\
    \textsuperscript{\rm 2}Space Engineering University,
    Beijing, China\\
    lijiahao243@mails.ucas.ac.cn,
    lixiaohe@aircas.ac.cn,
    huangjie241@mails.ucas.ac.cn,\\
    zhangkaixin25@mails.ucas.ac.cn,
    fanjunhao25@mails.ucas.ac.cn,
    wangyiru@aircas.ac.cn,\\
    fangyuqiang@nudt.edu.cn,
    wanghong@aircas.ac.cn,
    fanzd@aircas.ac.cn
}

\begin{document}

\maketitle

\begin{abstract}
Remote sensing visual question answering (VQA) requires models to integrate global structure and fine-grained visual evidence across spatial locations and scales according to the question. Models trained on general-purpose multimodal pretraining and instruction-tuning datasets commonly emphasize high-level semantics in natural images. When these models are adapted to remote sensing with standard LoRA, the shared, static low-rank updates do not explicitly distinguish modality-specific requirements or spatial variations in frequency content. Our analysis of a remote sensing VQA failure traces layerwise frequency responses and answer support and relates answer attention to spatial frequency responses. It shows similar frequency trajectories in Base and LoRA, together with incomplete target-region coverage. We present \textbf{FreqRoute} (Frequency-Guided Unified Routing for Low-Rank Adaptation), a parameter-efficient method for fine-grained remote sensing vision--language understanding. FreqRoute separates textual and visual adaptation within the decoder Q/K/V projections. For visual tokens, Haar wavelet decomposition constructs low- and high-frequency reconstructions alongside the original representation. Spatial, Low, and High experts process these complementary inputs. A token-wise router combines their updates according to local visual content, while image-conditioned layer scaling adjusts the fused visual residual across samples and decoder layers. A fixed total rank budget preserves parameter efficiency. Across Qwen3-VL-2B/4B/8B, FreqRoute improves VRSBench-VQA accuracy over the strongest compared parameter-efficient fine-tuning method by 2.65--2.85 points. Zero-shot evaluations on our newly constructed HF-RS-VQA and RSVQA-HR demonstrate cross-dataset generalization.
\end{abstract}

\section{Introduction}
\label{sec:introduction}

\begin{figure}[t]
\centering
\includegraphics[width=1.0\linewidth]{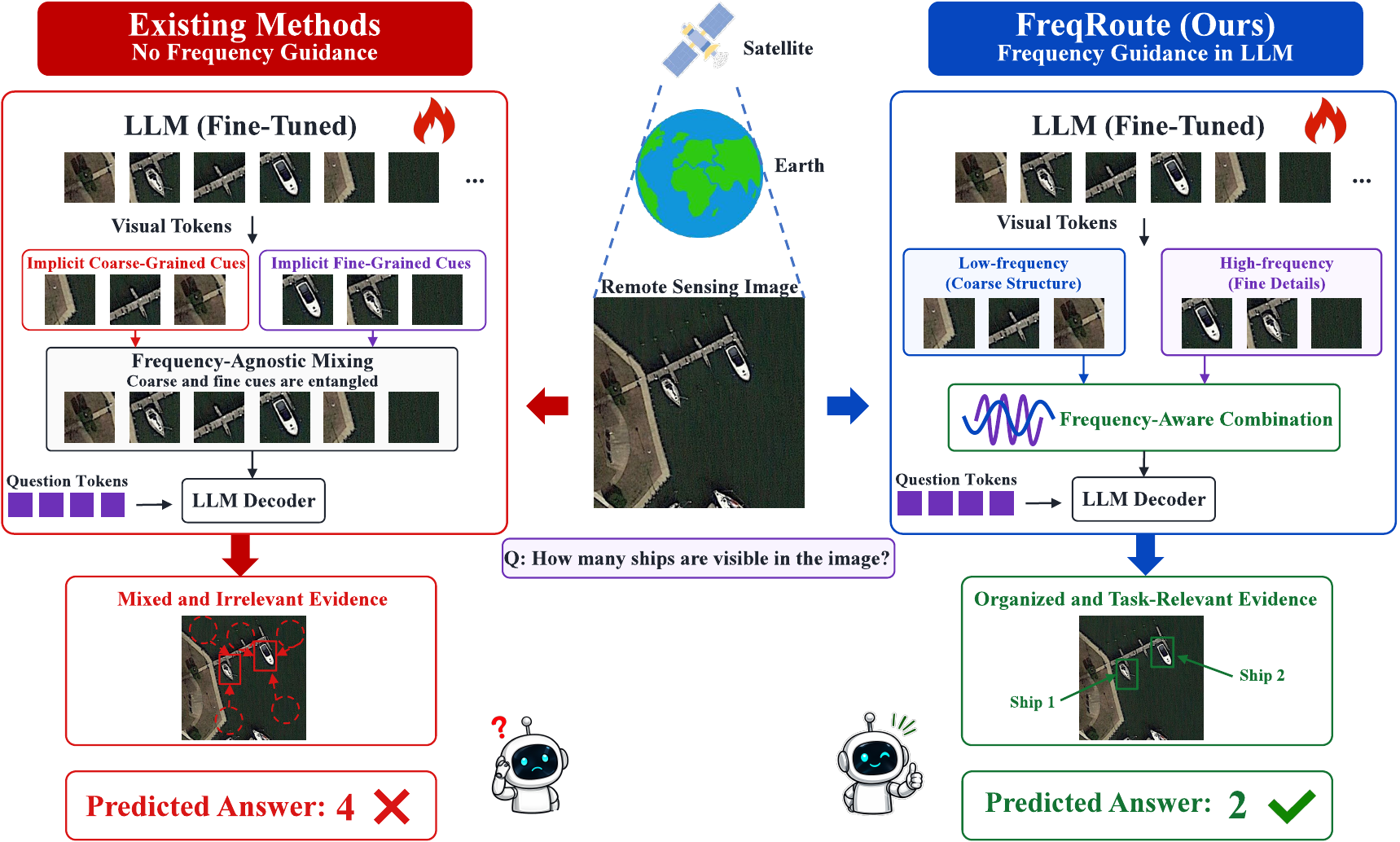}
\caption{Conceptual comparison between frequency-agnostic adaptation and FreqRoute. FreqRoute organizes low-frequency structure and high-frequency detail for fine-grained remote sensing reasoning.}
\label{fig:intro_concept}
\end{figure}

Multimodal large language models (MLLMs) extend remote sensing image analysis from closed-set recognition to interactive tasks such as captioning, visual question answering, grounding, and open-world interpretation \cite{weng2025vision,zhu2025skysense}. Recent benchmarks emphasize tiny objects, large-scale counting, fine-grained recognition, and spatial reasoning \cite{danish2025geobench,xu2026earthspatialbench}. Models trained on general-purpose multimodal pretraining and instruction-tuning datasets commonly emphasize high-level semantics in natural images. Remote sensing VQA depends on fine-grained evidence from imagery with overhead viewpoints, substantial scale variation, dense small targets, repetitive textures, and large homogeneous regions \cite{li2020object,huang2024deep,burges2025interactive}. Consequently, task-relevant evidence is spatially sparse and distributed across complementary cues. Coarse structures capture global layouts, whereas boundaries, textures, and small-object distinctions are reflected in local details \cite{zhang2025ctxmim}. In high-resolution imagery, decisive cues may occupy limited regions but require interpretation within the surrounding scene \cite{liu2026zoomearth,zhang2026geovis,li2025safe}. Effective remote sensing understanding therefore requires models to identify and integrate complementary visual evidence across spatial locations and scales.

Parameter-efficient fine-tuning offers a practical way to adapt these models to remote sensing requirements. LoRA freezes pretrained weights and learns low-rank residual updates \cite{hu2022lora,zhang2025parameter}. When applied to multimodal adaptation, LoRA typically uses the same adapter parameters for textual and visual tokens, with the low-rank transformations fixed across samples and token positions. This design does not explicitly distinguish their adaptation requirements \cite{wei2025moka,xu2026lever,dong2026rebalanceretrieveclosedloopsemantic}. The relevance of global structure, boundaries, textures, and background responses varies with image content and location. Input-conditioned expert methods improve adaptation flexibility \cite{wang-etal-2025-leo,ge2025dynamic}, but do not explicitly organize visual representations by frequency.

A frequency-domain view provides a direct way to organize these complementary cues. The Prism Hypothesis~\cite{fan2025uae} finds that semantic encoders emphasize low-frequency content, while pixel-oriented encoders retain more high-frequency detail. In remote sensing representations, low-frequency components tend to reflect regional layouts and smooth structures, whereas high-frequency components capture boundaries, textures, and local variations \cite{zhang2025wavelet,zhang2026frequency}. High-frequency responses may also arise from non-target regions such as water texture and shadows, making spatially selective modeling important. Our analysis illustrates broadly similar layerwise frequency patterns in Base and LoRA, while attention from the answer position does not consistently cover all relevant target regions.

Motivated by these observations, we propose \textbf{FreqRoute}, short for \textbf{Frequency-Guided Unified Routing for Low-Rank Adaptation}. As shown in Figure~\ref{fig:intro_concept}, FreqRoute separates textual and visual adaptation within the decoder Q/K/V projections. Text tokens use an independent LoRA branch. Visual tokens are processed by Spatial, Low, and High experts derived from the original representation and Haar wavelet reconstructions. A token-wise router combines expert updates at each visual position, while image-conditioned layer scaling adjusts the fused visual residual across samples and decoder layers. A fixed total rank budget preserves parameter efficiency.

Our contributions are threefold:
\begin{itemize}
\item We analyze a fine-grained remote sensing VQA failure by jointly examining layerwise frequency responses, answer support, and visual attention, identifying limited frequency differentiation and incomplete target-region coverage in Base and LoRA.
\item We introduce FreqRoute, which combines modality-specific adaptation, frequency-specialized visual experts, token-wise routing, and image-conditioned layer scaling.
\item Experiments across three Qwen3-VL scales show consistent gains over competing PEFT methods on VRSBench-VQA, outperforming the strongest PEFT baseline by 2.65--2.85 points, and demonstrate cross-dataset generalization on two external benchmarks.
\end{itemize}

\section{Related Work}
\label{sec:related_work}

\subsection{Remote Sensing Vision-Language Understanding}

Remote sensing vision-language research covers image captioning, visual question answering, and visual grounding. GeoChat supports image-level and region-level interaction in remote sensing MLLMs \cite{kuckreja2023geochat}. VRSBench provides a large-scale unified benchmark for these tasks \cite{li2024vrsbench}. Recent methods strengthen evidence acquisition from complex imagery. SkySense-O adopts vision-centric modeling for open-world recognition and grounding \cite{zhu2025skysense}. ZoomEarth uses adaptive cropping and zooming for ultra-high-resolution images \cite{liu2026zoomearth}. GeoViS progressively searches for tiny objects and spatial cues \cite{zhang2026geovis}. Frequency-aware low-rank adaptation within frozen language decoders remains underexplored.

\subsection{Parameter-Efficient Fine-Tuning}

LoRA introduces trainable low-rank weight updates \cite{hu2022lora}. DoRA applies low-rank adaptation to weight directions \cite{liu2024dora}. Conditional MixLoRA uses instance-conditioned mixtures of low-rank factors \cite{shen2024multimodal}. MokA employs modality-specific parameters for multimodal interaction \cite{wei2025moka}. RSAdapter introduces parallel adapters for remote sensing VQA \cite{wang2024rsadapter}. PERS combines lightweight visual adapters with cross-attention fusion \cite{he2024pers}. Routing functions have also been incorporated into vision-language low-rank bottlenecks \cite{qu2024introducing}. FreqRoute organizes decoder visual states into spatially aligned frequency representations and performs token-wise expert routing.

\subsection{Frequency-Domain Modeling and Adaptation}

Frequency decomposition separates global structures from local details. Wave-ViT uses invertible wavelet downsampling to retain high-frequency information \cite{wavevit2022}. FourierFT reconstructs dense updates from compact Fourier coefficients \cite{gao2024fourierft}. The Prism Hypothesis characterizes the frequency preferences of semantic and pixel-oriented encoders \cite{fan2025uae}. X-PFA adapts the amplitude and phase components of intermediate visual features for remote sensing VQA \cite{zhang2025xpfa}. FVMGN aligns spatial, frequency, and textual features for multimodal classification \cite{zhang2026frequency}. Earth-Adapter combines Fourier decomposition with routed adapters for geographic segmentation \cite{hu2026earthadapter}. FreqRoute constructs Spatial, Low, and High representations inside a frozen MLLM decoder. It combines their low-rank updates through token-wise routing.

\begin{figure*}[!t]
    \centering
    \begin{subfigure}[t]{0.235\textwidth}
        \centering
        \includegraphics[width=\linewidth]{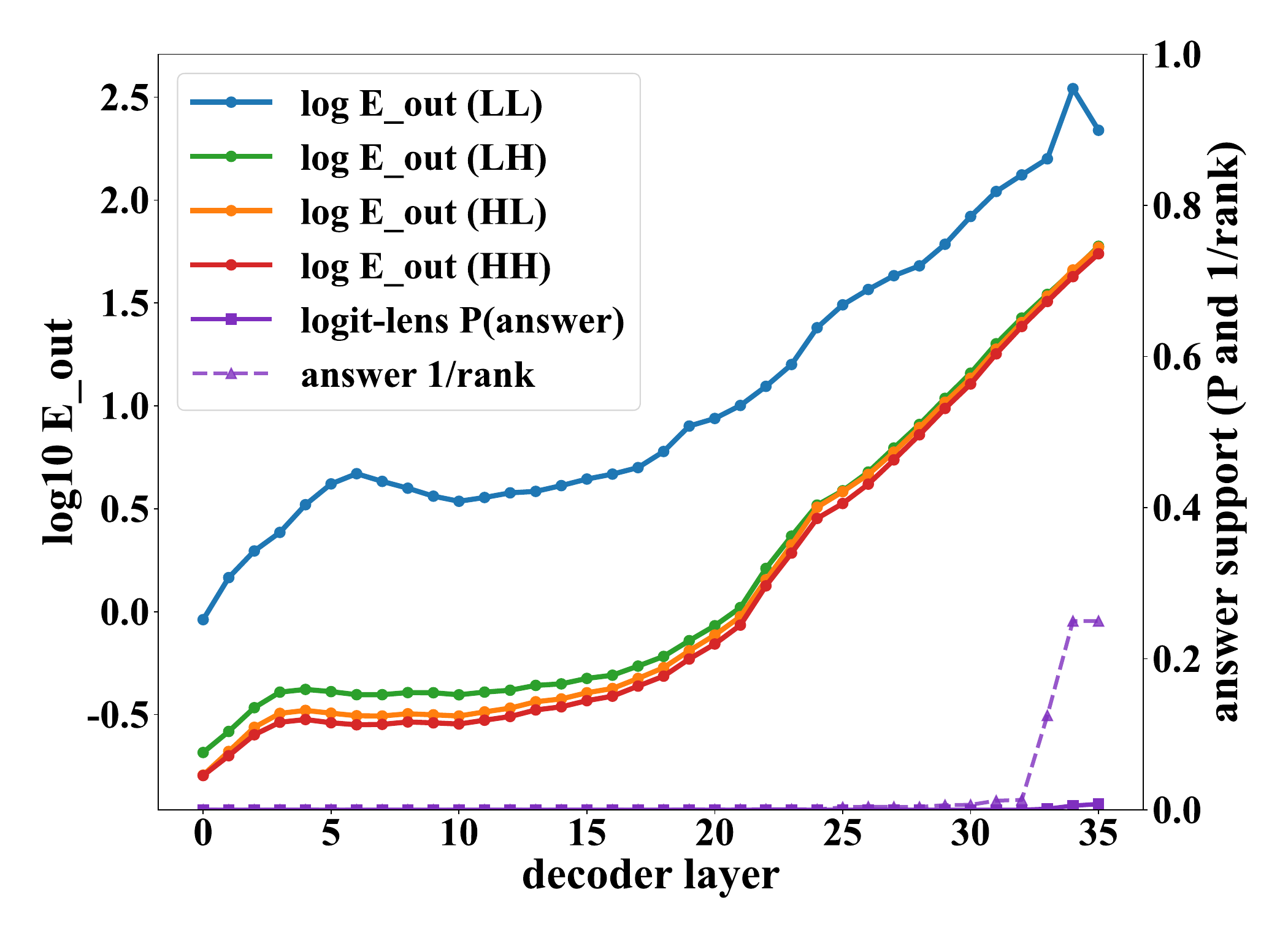}
        \caption{Base frequency evolution and answer support.}
        \label{fig:frequency_base}
    \end{subfigure}
    \hfill
    \begin{subfigure}[t]{0.235\textwidth}
        \centering
        \includegraphics[width=\linewidth]{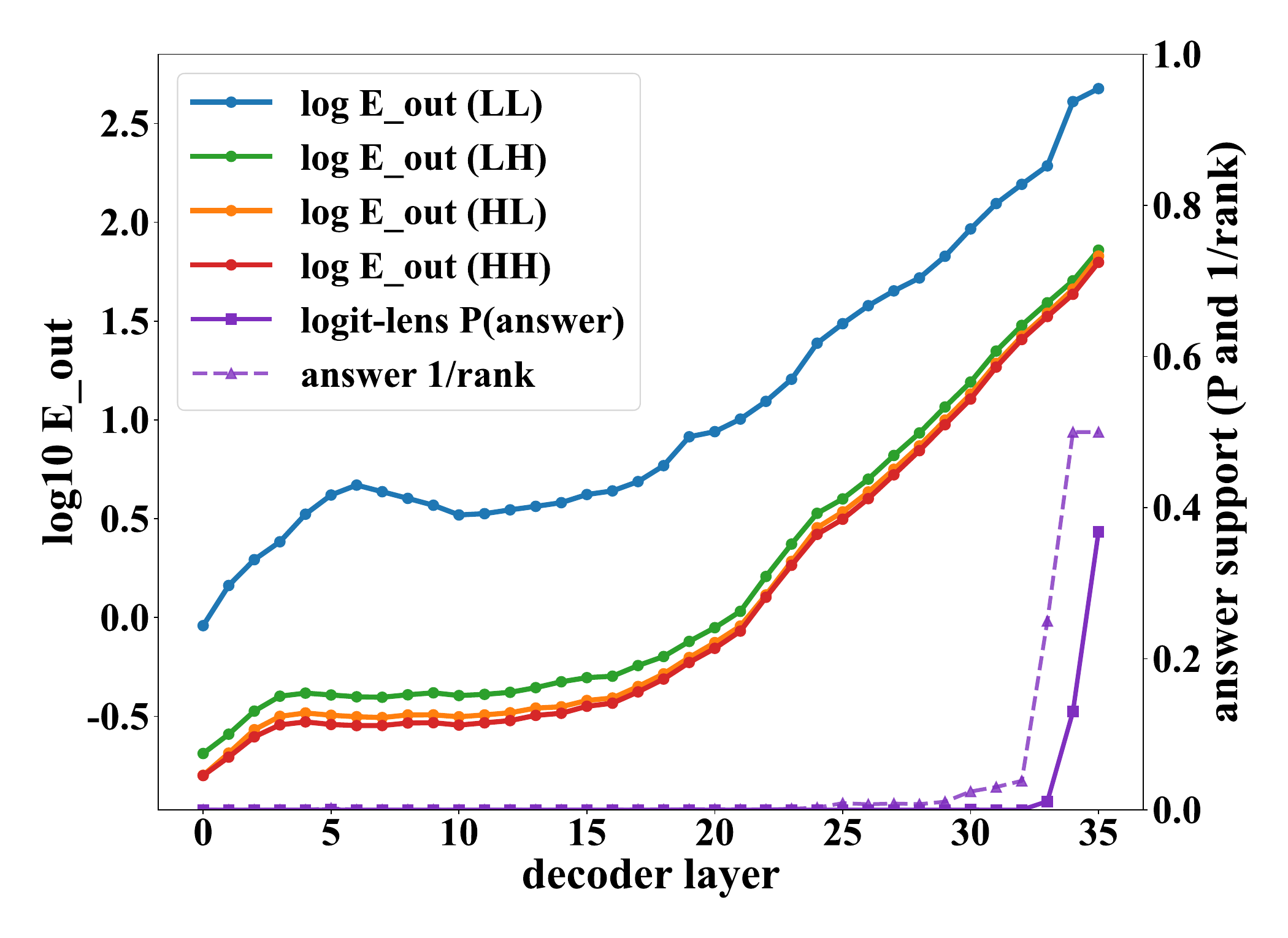}
        \caption{LoRA frequency evolution and answer support.}
        \label{fig:frequency_lora}
    \end{subfigure}
    \hfill
    \begin{subfigure}[t]{0.235\textwidth}
        \centering
        \includegraphics[width=\linewidth]{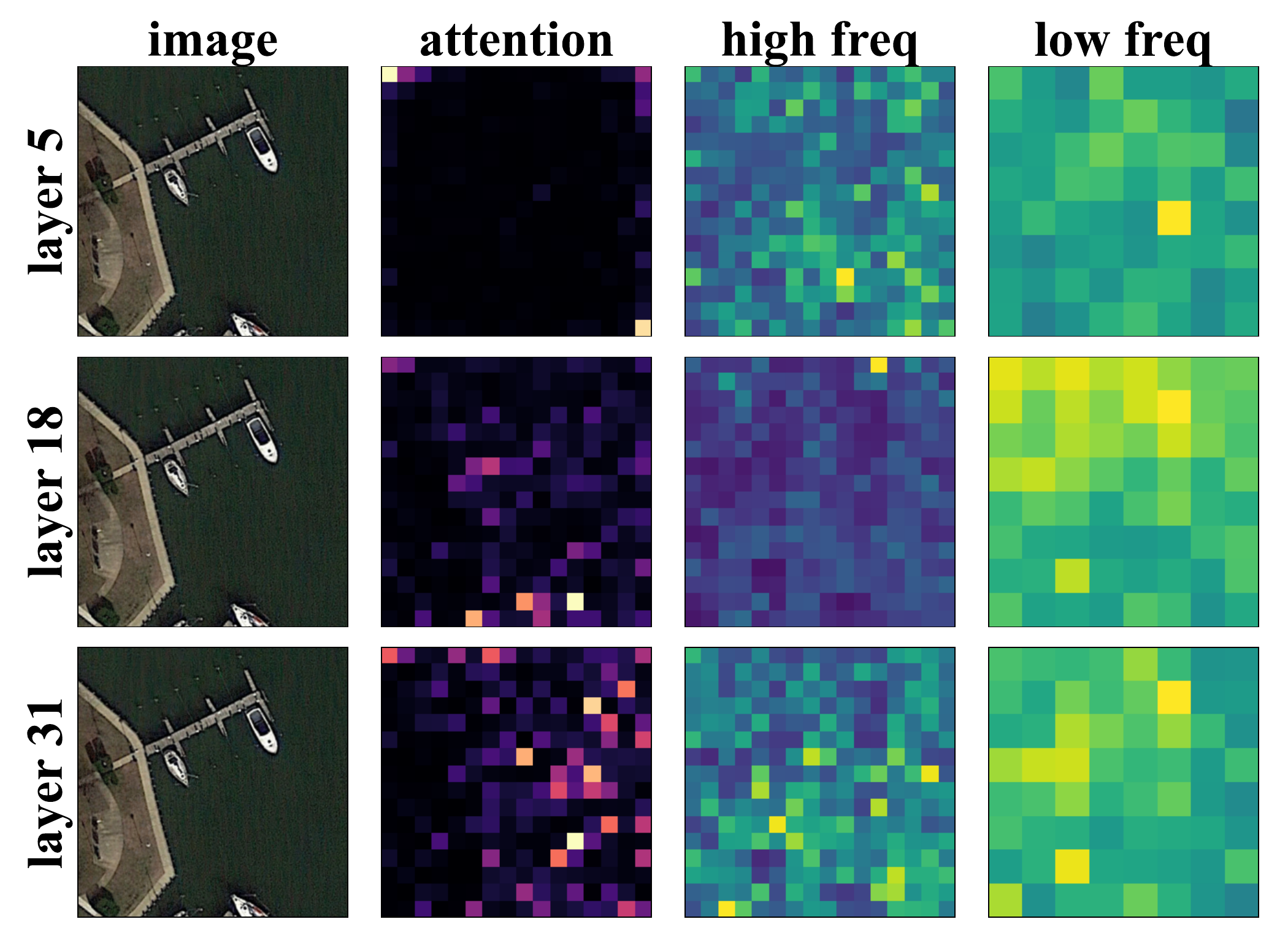}
        \caption{Base attention and spatial frequency responses.}
        \label{fig:spatial_base}
    \end{subfigure}
    \hfill
    \begin{subfigure}[t]{0.235\textwidth}
        \centering
        \includegraphics[width=\linewidth]{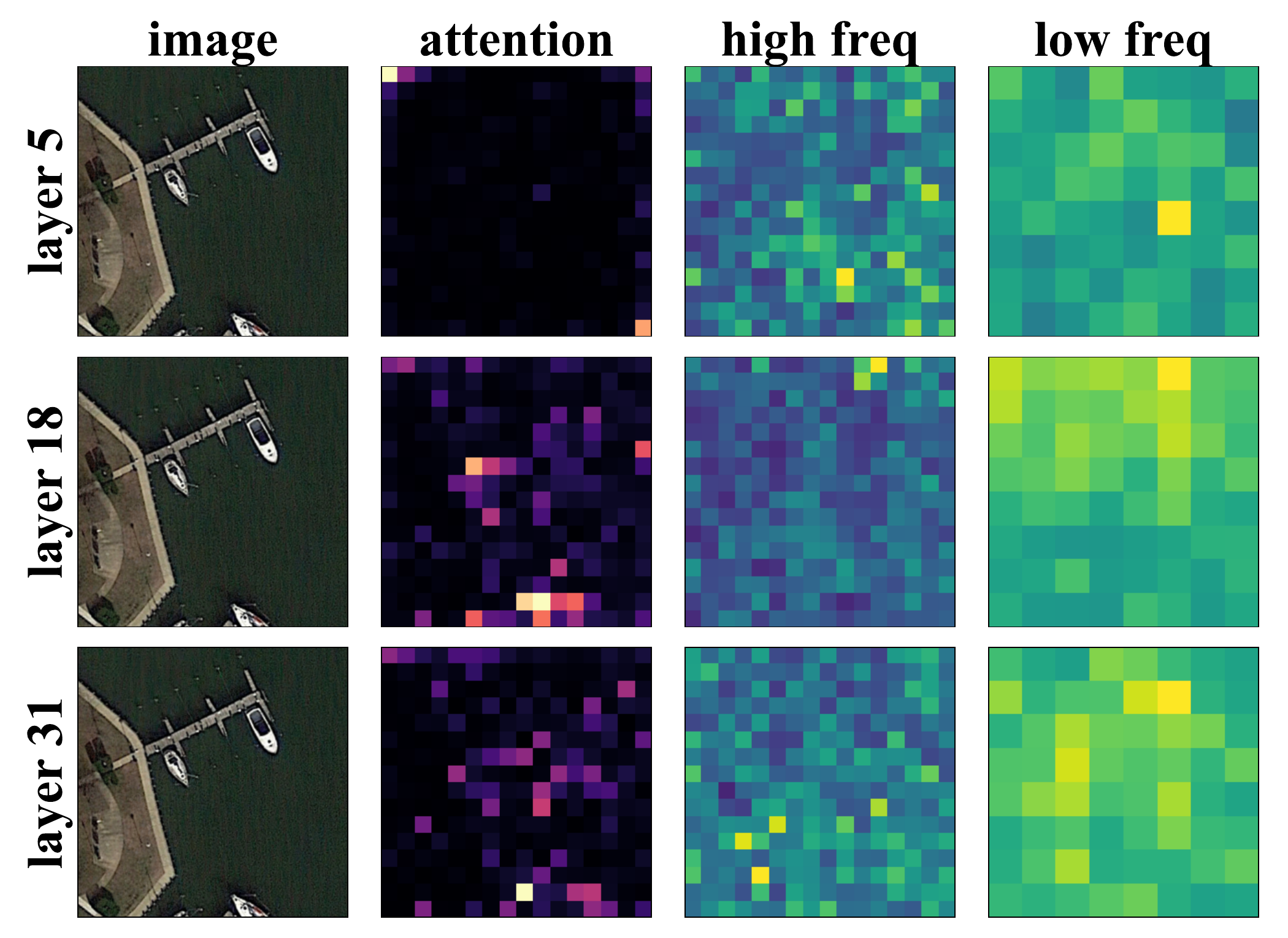}
        \caption{LoRA attention and spatial frequency responses.}
        \label{fig:spatial_lora}
    \end{subfigure}

    \caption{Analysis of Base and LoRA on the same ship-counting case. Panels (a) and (b) show layerwise Haar subband logarithmic energy and Logit Lens support for the reference answer. Panels (c) and (d) show attention from the answer position to visual tokens and reconstructed frequency responses at layers 5, 18, and 31. Each spatial map is normalized independently. Comparisons across maps focus on spatial distribution.}
    \label{fig:problem_analysis}
\end{figure*}

\section{Problem Analysis}
\label{sec:problem_analysis}

Fine-grained remote sensing understanding requires complementary frequency cues. Low-frequency representations tend to preserve regional layouts and object structures, while high-frequency representations emphasize boundaries, textures, and small-target details \cite{zhang2025wavelet,zhang2026frequency}. Both components may contain task-irrelevant responses, requiring spatially selective integration.

We analyze Qwen3-VL-8B-Instruct \cite{Qwen3-VL} on a VRSBench ship-counting scene with adjacent targets and complex spatial-frequency cues. For the question ``How many ships are visible in the image?'', the reference answer is 2 and the Base prediction is 4. Correct counting requires distinguishing the two ships from the dock, water texture, wakes, and surrounding structures. Base and LoRA are analyzed under identical input and preprocessing settings at matched decoder layers.

Let \(t_a\) denote the sequence position of the first reference answer token. Its causal prediction position is \(p=t_a-1\). We measure answer probability, reciprocal rank, and attention to visual tokens at \(p\). Causal masking prevents \(p\) from accessing the answer tokens. Capitalization and leading spaces create equivalent forms of the first answer token. We group these forms into \(\mathcal{Y}^{*}\).

\subsection{Layerwise Frequency Evolution and Answer Formation}
\label{subsec:frequency_answer_analysis}

At decoder layer \(l\), the visual output states are restored to a grid \(X_l^{\mathrm{out,vis}}\in\mathbb{R}^{H\times W\times D}\). A one-level orthonormal Haar transform produces four subbands \(\mathcal{B}=\{LL,LH,HL,HH\}\). Their logarithmic energy is defined as
\begin{equation}
\begin{aligned}
\{B_{l,b}\}_{b\in\mathcal{B}}
&=
\mathcal{W}\!\left(X_l^{\mathrm{out,vis}}\right),\\
S_{l,b}
&=
\log_{10}\!\left(
\frac{\lVert B_{l,b}\rVert_F^2}{N_bD}
+\varepsilon
\right).
\end{aligned}
\label{eq:subband_energy}
\end{equation}
Here \(N_b\) denotes the number of spatial coefficients in subband \(b\), and \(\varepsilon>0\) is a numerical stability constant. The grid comes from the unnormalized residual stream. The resulting energies characterize aggregate frequency responses, enabling comparisons of trajectory shapes and relative subband ordering under matched settings.

Let \(h_{l,p}^{\mathrm{out}}\) denote the layer output at prediction position \(p\). Following the standard Logit Lens diagnostic \cite{belrose2023eliciting}, we project it into the vocabulary space as \(z_l=\operatorname{LMHead}(\operatorname{FinalNorm}(h_{l,p}^{\mathrm{out}}))\) using the original final normalization and language model head. Let \(r_l=\min_{y\in\mathcal{Y}^{*}}\operatorname{rank}_{z_l}(y)\), where rank one denotes the highest logit. The reciprocal rank is \(\operatorname{RR}_l=1/r_l\). Support for the reference answer is measured by
\begin{equation}
P_l(\mathcal{Y}^{*})
=
\sum_{y\in\mathcal{Y}^{*}}
[\operatorname{Softmax}(z_l)]_y.
\label{eq:answer_support}
\end{equation}
The probability aggregates support across valid forms of the first answer token. Reciprocal rank reflects the position of the highest-ranked valid form.

Panels (a) and (b) of Figure~\ref{fig:problem_analysis} show similar layerwise trajectories for Base and LoRA, with closely aligned high-frequency bands and higher \(LL\) energy. Both models assign low probability to the reference answer across most layers. LoRA increases answer probability and reciprocal rank near the output, while the reference answer remains below the top-ranked prediction. These observations reveal similar aggregate frequency patterns alongside changes in late-layer answer support.

\begin{figure*}[t]
    \centering
    \includegraphics[width=0.8\textwidth]{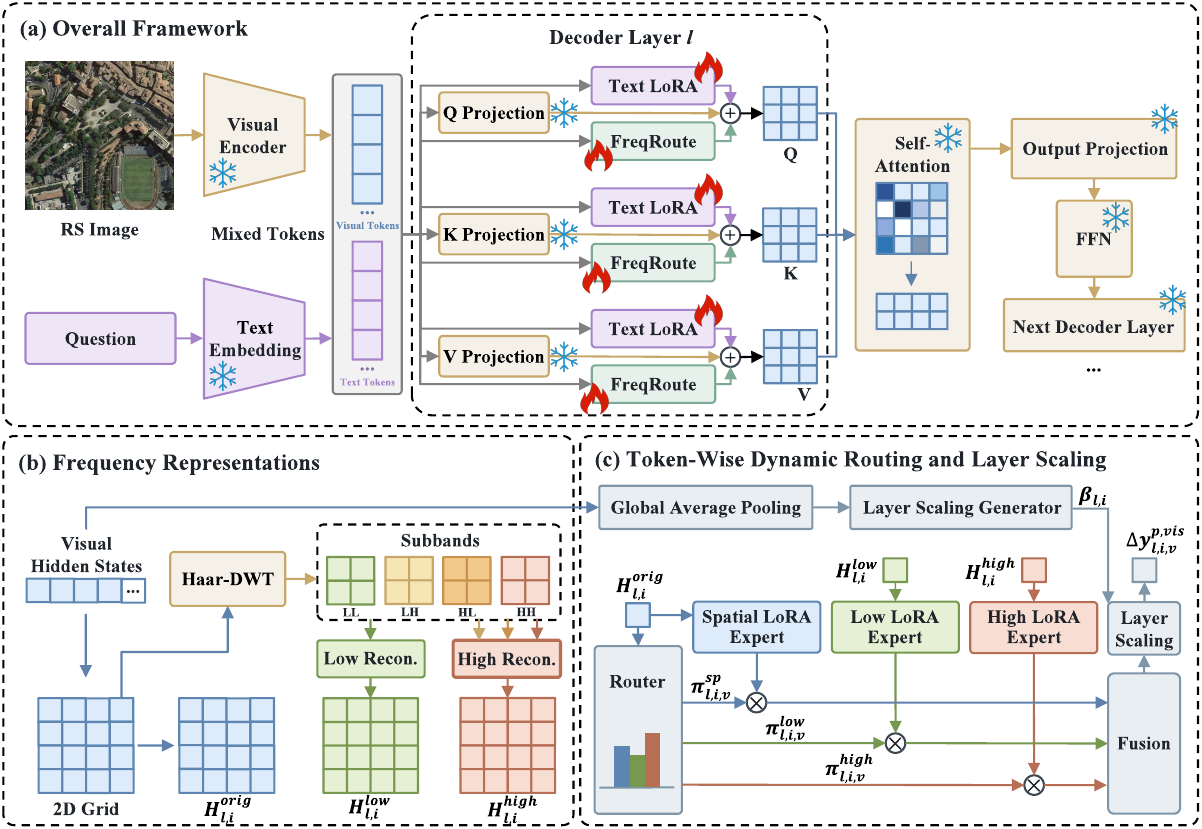}
    \caption{Overview of FreqRoute. (a) At decoder layer \(l\), text and visual positions receive separate low-rank residuals in the Q/K/V projections. Snowflake and flame icons denote frozen and trainable modules, respectively. (b) Haar decomposition and reconstruction produce Original, Low, and High visual representations. (c) Token-wise routing combines three expert updates, and image-conditioned layer scaling controls the fused visual residual.}
    \label{fig:freqroute_framework}
\end{figure*}

\subsection{Answer Attention and Spatial Frequency Responses}
\label{subsec:attention_frequency_analysis}

To examine the spatial distribution of visual responses associated with answer prediction, we inspect layers 5, 18, and 31, representing shallow, middle, and deep decoder stages, respectively.

For visual token \(v\in\mathcal{V}\), let \(A_{l,h}(p,v)\) denote the attention weight from prediction position \(p\) at head \(h\). The attention averaged across heads and its total mass over visual tokens are
\begin{equation}
\begin{aligned}
\bar{A}_l(v)
&=
\frac{1}{N_{\mathrm{head}}}
\sum_{h=1}^{N_{\mathrm{head}}}
A_{l,h}(p,v),\\
m_l^{\mathrm{vis}}
&=
\sum_{v\in\mathcal{V}}
\bar{A}_l(v).
\end{aligned}
\label{eq:visual_attention_mass}
\end{equation}
The normalized spatial distribution is \(\widetilde{A}_l(v)=\bar{A}_l(v)/(m_l^{\mathrm{vis}}+\varepsilon)\), where \(m_l^{\mathrm{vis}}\) denotes the total attention mass over visual tokens. The independently normalized maps support qualitative comparisons of relative spatial response patterns.

Frequency responses are computed from the normalized visual states \(\bar{H}_l^{\mathrm{vis}}\in\mathbb{R}^{H\times W\times D}\) immediately before the Q/K/V projections. We apply \(\{C_{l,b}\}_{b\in\mathcal{B}}=\mathcal{W}(\bar{H}_l^{\mathrm{vis}})\). The low-frequency and high-frequency representations are reconstructed as
\begin{equation}
\begin{aligned}
Z_l^{\mathrm{low}}
&=
\mathcal{W}^{-1}
(C_{l,LL},0,0,0),\\
Z_l^{\mathrm{high}}
&=
\mathcal{W}^{-1}
(0,C_{l,LH},C_{l,HL},C_{l,HH}).
\end{aligned}
\label{eq:spatial_frequency_reconstruction}
\end{equation}

For \(c\in\{\mathrm{low},\mathrm{high}\}\), the response at visual position \(v\) is measured by the channelwise mean squared magnitude
\begin{equation}
M_l^{c}(v)
=
\frac{1}{D}
\sum_{d=1}^{D}
\bigl(Z_l^{c}(v,d)\bigr)^2.
\label{eq:spatial_frequency_response}
\end{equation}
The energy curves use visual output states. The spatial maps use normalized visual states before the Q/K/V projections. Their scales are interpreted separately.

Panel (c) of Figure~\ref{fig:problem_analysis} shows that Base attention shifts from image boundaries toward interior structures across decoder layers, with responses distributed over the dock and surrounding regions. Panel (d) shows changes in LoRA attention peaks at layers 18 and 31. Both models exhibit incomplete joint coverage of the two ships in this scene.

The low-frequency maps preserve coarse scene structures, while the high-frequency maps capture ship contours, dock edges, and water texture. These spatial responses illustrate the complementary characteristics of frequency components and the coexistence of target and background cues.

The case-level observations motivate spatially aligned frequency representations and adaptive integration of local visual cues. FreqRoute accordingly introduces frequency-specific visual experts and token-wise routing, together with image-conditioned residual modulation across decoder layers.

\section{Method}
\label{sec:method}

\subsection{Overview}
\label{subsec:method_overview}

FreqRoute adapts MLLMs whose visual embeddings are inserted into the language model sequence with a recoverable two-dimensional order. It is applied only to the decoder Q/K/V projections, and all backbone parameters remain frozen. The same architecture is used at each adapted decoder layer, with layer-specific trainable parameters. Text and visual positions receive separate low-rank residuals. Only the branch associated with the token type contributes at each sequence position.

Let \(l\) index the decoder layer, \(i\) the input sample, and \(p\in\{q,k,v\}\) the projection. Let \(\bar h_{l,i,u}\in\mathbb{R}^{d}\) denote the normalized hidden state at sequence position \(u\), and let \(W_l^p\in\mathbb{R}^{d_p\times d}\) denote the frozen projection matrix. For sample \(i\), \(\mathcal{T}_i\) and \(\mathcal{V}_i\) denote the text and visual positions. The adapted projection is
\begin{equation}
y_{l,i,u}^{p}
=
W_l^p\bar h_{l,i,u}
+
\begin{cases}
\Delta y_{l,i,u}^{p,\mathrm{text}}, & u\in\mathcal{T}_i,\\
\Delta y_{l,i,u}^{p,\mathrm{vis}}, & u\in\mathcal{V}_i.
\end{cases}
\label{eq:token_specific_adaptation}
\end{equation}

For a text position \(s\in\mathcal{T}_i\), the residual is \(\Delta y_{l,i,s}^{p,\mathrm{text}}=(\alpha_{\mathrm{text}}^p/r_{\mathrm{text}}^p)B_{l,\mathrm{text}}^pA_{l,\mathrm{text}}^p\bar h_{l,i,s}\), where \(A_{l,\mathrm{text}}^p\in\mathbb{R}^{r_{\mathrm{text}}^p\times d}\) and \(B_{l,\mathrm{text}}^p\in\mathbb{R}^{d_p\times r_{\mathrm{text}}^p}\). The visual residual is generated by frequency-specific experts, token-wise routing, and layer scaling. Panel (c) of Figure~\ref{fig:freqroute_framework} depicts this visual branch for a generic projection \(p\). The visual representations, routing weights, and layer factor are shared across Q, K, and V within layer \(l\). Each projection retains independent low-rank matrices. Question and answer positions access the adapted visual evidence through the original self-attention mechanism.

\subsection{Frequency Representations and Visual Experts}
\label{subsec:frequency_experts}

The ordered normalized visual states are restored to the grid \(H_{l,i}^{\mathrm{orig}}\in\mathbb{R}^{H_i\times W_i\times d}\), where \(H_{l,i}^{\mathrm{orig}}(v)=\bar h_{l,i,v}\) under the flattened visual-token order. A one-level orthonormal Haar transform is applied independently to each feature channel, producing \((C_{l,i}^{LL},C_{l,i}^{LH},C_{l,i}^{HL},C_{l,i}^{HH})=\mathcal{W}(H_{l,i}^{\mathrm{orig}})\). The Low representation is reconstructed from the \(LL\) subband, and the High representation is reconstructed from the three detail subbands:
\begin{equation}
\begin{aligned}
H_{l,i}^{\mathrm{low}}
&=
\mathcal{W}^{-1}
(C_{l,i}^{LL},0,0,0),\\
H_{l,i}^{\mathrm{high}}
&=
\mathcal{W}^{-1}
(0,C_{l,i}^{LH},C_{l,i}^{HL},C_{l,i}^{HH}).
\end{aligned}
\label{eq:method_frequency_decomposition}
\end{equation}
Padding introduced for odd spatial dimensions is removed after reconstruction.

At visual position $v$, the three expert inputs are $z_{l,i,v}^{\mathrm{sp}}=H_{l,i}^{\mathrm{orig}}(v)$, $z_{l,i,v}^{\mathrm{low}}=H_{l,i}^{\mathrm{low}}(v)$, and $z_{l,i,v}^{\mathrm{high}}=H_{l,i}^{\mathrm{high}}(v)$. The Original representation retains the complete token state and shares the same spatial grid with the reconstructed Low and High representations. It therefore provides a unified conditioning signal for expert routing. The Low input emphasizes regional layout and smooth structure. The High input emphasizes boundaries, textures, and local variation.

For expert \(e\in\mathcal{E}=\{\mathrm{sp},\mathrm{low},\mathrm{high}\}\), the update for projection \(p\) is
\begin{equation}
\delta_{l,i,v}^{p,e}
=
\frac{\alpha_e^p}{r_e^p}
B_{l,e}^p
A_{l,e}^p
z_{l,i,v}^{e},
\label{eq:visual_expert}
\end{equation}
where \(A_{l,e}^p\in\mathbb{R}^{r_e^p\times d}\) and \(B_{l,e}^p\in\mathbb{R}^{d_p\times r_e^p}\). The High representation receives no fixed spectral amplification. Its contribution is learned through the expert parameters and routing weights. Haar DWT provides localized frequency decomposition and exact reconstruction, which preserves the spatial correspondence required by token-wise routing \cite{wavevit2022}.

\subsection{Token-Wise Routing and Layer Scaling}
\label{subsec:routing_scaling}

The relevance of each representation varies across visual positions. A linear router uses the complete Original token state to predict three expert weights:
\begin{equation}
\begin{aligned}
\boldsymbol{\pi}_{l,i,v}
&=
\operatorname{softmax}
\left(
W_l^{R}H_{l,i}^{\mathrm{orig}}(v)+b_l^{R}
\right),\\
\widetilde{\Delta y}_{l,i,v}^{p,\mathrm{vis}}
&=
\sum_{e\in\mathcal{E}}
\pi_{l,i,v}^{e}\delta_{l,i,v}^{p,e}.
\end{aligned}
\label{eq:token_routing}
\end{equation}
Here \(W_l^{R}\in\mathbb{R}^{3\times d}\), \(b_l^{R}\in\mathbb{R}^{3}\), and \(\boldsymbol{\pi}_{l,i,v}=(\pi_{l,i,v}^{\mathrm{sp}},\pi_{l,i,v}^{\mathrm{low}},\pi_{l,i,v}^{\mathrm{high}})\). These components correspond to the three routing paths in Figure~\ref{fig:freqroute_framework}. The softmax weights form a convex combination and are shared across the Q, K, and V expert outputs within the same layer.

Token-wise routing controls the local expert composition at each visual position. Global average pooling produces an image-level descriptor for controlling the visual residual strength at the current decoder layer:
\begin{equation}
\begin{aligned}
c_{l,i}
&=
\frac{1}{|\mathcal{V}_i|}
\sum_{v\in\mathcal{V}_i}
H_{l,i}^{\mathrm{orig}}(v),\\
\beta_{l,i}
&=
1+\lambda_{\beta}
\tanh\!\left(
(w_l^{\beta})^{\top}c_{l,i}
+b_l^{\beta}
\right),\\
\Delta y_{l,i,v}^{p,\mathrm{vis}}
&=
\beta_{l,i}
\widetilde{\Delta y}_{l,i,v}^{p,\mathrm{vis}}.
\end{aligned}
\label{eq:layer_scaling}
\end{equation}
Here \(w_l^{\beta}\in\mathbb{R}^{d}\), \(b_l^{\beta}\in\mathbb{R}\), and \(0<\lambda_{\beta}<1\). The resulting factor satisfies \(\beta_{l,i}\in(1-\lambda_{\beta},1+\lambda_{\beta})\). The router controls expert proportions at each visual position. Spatial selection remains governed by token-wise routing. The layer factor regulates the fused visual residual for sample $i$ at layer $l$. The final residual $\Delta y_{l,i,v}^{p,\mathrm{vis}}$ corresponds to the output marked in Figure~\ref{fig:freqroute_framework}.

\subsection{Parameter Budget and Optimization}
\label{subsec:parameter_training}

For each projection, the text branch and three visual experts satisfy \(r_{\mathrm{text}}^p+r_{\mathrm{sp}}^p+r_{\mathrm{low}}^p+r_{\mathrm{high}}^p=R^p\). The main configuration divides \(R^p\) equally among the four branches. Their combined low-rank parameter count is \((d+d_p)R^p\), equal to that of one LoRA branch with rank \(R^p\). The router and layer scaling generator provide the only additional parameters, which are included in all reported trainable parameter counts.

All text and visual \(B\) matrices are initialized to zero. The router parameters are initialized to zero, giving \(\pi_{l,i,v}^{e}=1/3\). The layer scaling generator starts from \(w_l^{\beta}=0\) and \(b_l^{\beta}=0\), giving \(\beta_{l,i}=1\). FreqRoute therefore reproduces the frozen backbone at initialization. Training minimizes autoregressive cross entropy over answer tokens. No auxiliary routing loss or frequency regularizer is used.

\section{Experiments}
\label{sec:experiments}

\subsection{Experimental Setup}

\begin{table*}[t]
\centering
\setlength{\tabcolsep}{3pt}
\small
\begin{tabular*}{\textwidth}{
    @{\extracolsep{\fill}}
    cl*{11}{c}
    @{}
}
\toprule
Backbone
& Method
& Category
& Presence
& Quantity
& Color
& Shape
& Size
& Position
& Direction
& Scene
& Reasoning
& Overall \\
\midrule
\multirow{7}{*}{2B}
& Base      & 63.25 & 84.17 & 48.87 & 75.69 & 62.61 & 49.55 & 59.63 & 48.22 & 72.86 & 69.40 & 66.52 \\
& LoRA      & 78.95 & 87.70 & 55.35 & 71.41 & 73.51 & 54.20 & 67.69 & 45.49 & 79.44 & 69.07 & 72.80 \\
& DoRA      & 79.24 & 87.76 & 55.51 & 71.46 & 72.38 & 55.29 & 68.50 & 47.80 & 79.27 & 70.73 & 73.05 \\
& GraLoRA   & 80.33 & 88.66 & 55.73 & 72.39 & 74.49 & 55.39 & 69.20 & 49.90 & 80.37 & 71.40 & 73.89 \\
& RandLoRA  & 79.97 & 88.17 & 55.20 & 71.25 & 74.13 & 58.35 & 69.74 & 52.11 & 79.94 & 71.78 & 73.38 \\
& MixLoRA   & 79.52 & 90.20 & 55.48 & 73.49 & 74.77 & 54.50 & 67.45 & 53.25 & 80.76 & 74.28 & 74.03 \\
& FreqRoute & \textbf{82.79} & \textbf{92.34} & \textbf{58.69} & \textbf{75.75} & \textbf{76.11} & \textbf{58.56} & \textbf{71.72} & \textbf{55.56} & \textbf{83.21} & \textbf{74.72} & \textbf{76.88} \\
\midrule
\multirow{7}{*}{4B}
& Base      & 64.87 & 82.26 & 48.46 & 74.87 & 69.01 & 51.83 & 62.20 & 54.72 & 76.39 & 70.51 & 67.46 \\
& LoRA      & 80.46 & 88.10 & 57.73 & 72.39 & 74.56 & 58.16 & 69.68 & 53.88 & 80.35 & 72.39 & 74.36 \\
& DoRA      & 80.40 & 88.03 & 57.89 & 71.85 & 74.33 & 58.13 & 70.54 & 55.25 & 79.88 & 71.73 & 74.29 \\
& GraLoRA   & 80.75 & 89.02 & 58.71 & 72.56 & 76.04 & 59.45 & 71.02 & 52.41 & 80.72 & 73.50 & 75.13 \\
& RandLoRA  & 80.07 & 87.89 & 57.73 & 72.39 & 74.42 & 57.27 & 70.42 & 55.14 & 80.31 & 71.29 & 74.33 \\
& MixLoRA   & 80.53 & 90.20 & 58.52 & 74.20 & 76.11 & 58.56 & 69.82 & 55.35 & 81.82 & 73.50 & 75.43 \\
& FreqRoute & \textbf{83.60} & \textbf{92.44} & \textbf{61.39} & \textbf{77.01} & \textbf{77.72} & \textbf{61.03} & \textbf{73.87} & \textbf{57.44} & \textbf{83.99} & \textbf{76.16} & \textbf{78.22} \\
\midrule
\multirow{7}{*}{8B}
& Base      & 66.18 & 84.85 & 48.93 & 76.17 & 70.56 & 54.10 & 62.49 & 57.65 & 75.94 & 71.51 & 68.57 \\
& LoRA      & 82.65 & 90.04 & 58.38 & 74.90 & 76.11 & 61.13 & 72.63 & 60.17 & 80.93 & 72.39 & 76.18 \\
& DoRA      & 81.63 & 89.87 & 59.38 & 75.27 & 76.11 & 59.35 & 72.08 & 57.86 & 81.61 & 73.06 & 76.14 \\
& GraLoRA   & 82.72 & 90.88 & 59.63 & 75.46 & 77.93 & 62.91 & 73.18 & 59.12 & 82.25 & 75.06 & 77.05 \\
& RandLoRA  & 82.68 & 89.56 & 58.74 & 74.00 & 75.83 & 60.34 & 71.91 & 53.25 & 82.38 & 71.18 & 75.98 \\
& MixLoRA   & 82.17 & 91.40 & 58.69 & 76.48 & 77.02 & 59.64 & 72.20 & 59.54 & 83.03 & 74.28 & 76.82 \\
& FreqRoute & \textbf{85.02} & \textbf{93.72} & \textbf{62.22} & \textbf{78.73} & \textbf{79.41} & \textbf{67.26} & \textbf{75.72} & \textbf{60.59} & \textbf{85.31} & \textbf{75.39} & \textbf{79.70} \\
\bottomrule
\end{tabular*}
\caption{Accuracy (\%) on the VRSBench-VQA test set across backbone scales and adaptation strategies.}
\label{tab:vrsbench_main_results}
\end{table*}

\textbf{Datasets.}
VRSBench-VQA \cite{li2024vrsbench} contains 29,614 images and 123,221 open-ended question-answer pairs across ten question types. We train all adaptation methods on its 85,813 training questions and report overall and type-level accuracy on the fixed test set of 37,408 questions under the official protocol.

We further evaluate zero-shot generalization on HF-RS-VQA and RSVQA-HR \cite{lobry2020rsvqa}. For this study, we construct HF-RS-VQA to evaluate fine-grained remote sensing understanding. It contains 29,184 multiple-choice questions covering object existence, counting, attribute recognition, spatial relations, and geometric reasoning. Model responses are mapped to the provided candidate options before accuracy calculation. RSVQA-HR contains 10,659 high-resolution orthoimages and approximately 1.06 million questions covering Count, Presence, Comparison, and Area. Both datasets are used only for zero-shot evaluation.

\textbf{Compared methods and model settings.}
We compare Base \cite{Qwen3-VL}, LoRA \cite{hu2022lora}, DoRA \cite{liu2024dora}, GraLoRA \cite{jung2025gralora}, RandLoRA \cite{albert2025randlora}, MixLoRA \cite{shen2024multimodal}, and FreqRoute on Qwen3-VL-2B, Qwen3-VL-4B, and Qwen3-VL-8B. All adaptation methods update only the decoder $Q$, $K$, and $V$ projections, with all other backbone parameters frozen. Rank settings closely match the effective trainable parameter counts. FreqRoute uses a total rank of 32, with rank 8 assigned to the text branch and each visual expert. We set $\lambda_{\beta}=0.5$ for all scales.

\textbf{Training and implementation details.}
All methods share identical training and evaluation settings within each model scale. We train for two epochs using PyTorch AdamW with an initial learning rate of $1\times10^{-4}$. A cosine schedule with a warm-up ratio of 0.03 is used. The effective global batch size is 16, and training uses BF16 precision. Dynamic-resolution preprocessing limits the image area to between 65,536 and 262,144 pixels. The maximum sequence length is 8192.

\subsection{Main Results}

\paragraph{In-distribution performance on VRSBench.}
Table~\ref{tab:vrsbench_main_results} shows that FreqRoute achieves 76.88\%, 78.22\%, and 79.70\% overall accuracy on the 2B, 4B, and 8B backbones, respectively. It outperforms the strongest competing PEFT method by 2.85, 2.79, and 2.65 percentage points, with gains of 4.08, 3.86, and 3.52 points over LoRA. The improvements over Base range from 10.36 to 11.13 points. FreqRoute also achieves the highest accuracy in all ten question types at every scale. On the 8B backbone, the largest margins over the best competing results occur in Size (+4.35), Quantity (+2.59), and Position (+2.54). These results demonstrate consistent gains across object attributes, spatial understanding, and reasoning.

\begin{figure*}[t]
    \centering
    \begin{subfigure}[t]{0.30\textwidth}
        \centering
        \includegraphics[width=\linewidth]{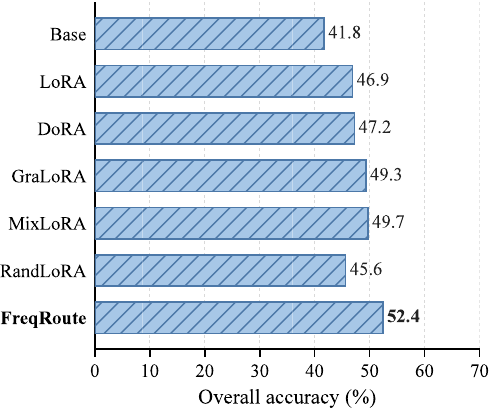}
        \caption{Zero-shot results on HF-RS-VQA.}
        \label{fig:hfrsvqa_generalization}
    \end{subfigure}
    \hfill
    \begin{subfigure}[t]{0.30\textwidth}
        \centering
        \includegraphics[width=\linewidth]{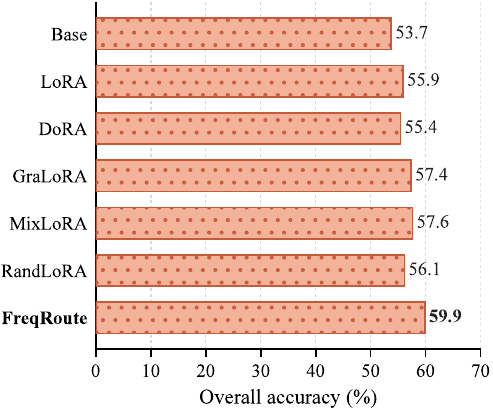}
        \caption{Zero-shot results on RSVQA-HR.}
        \label{fig:rsvqahr_generalization}
    \end{subfigure}
    \hfill
    \begin{subfigure}[t]{0.36\textwidth}
        \centering
        \includegraphics[width=\linewidth]{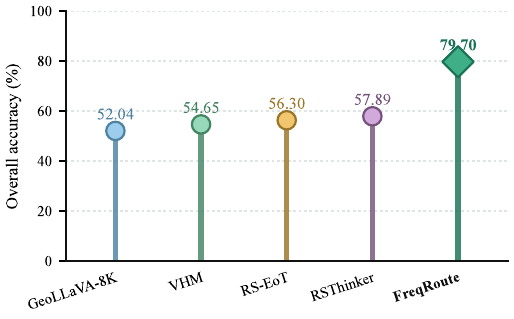}
        \caption{Comparison with remote-sensing-specific models on VRSBench.}
        \label{fig:rsvlm_comparison}
    \end{subfigure}
    \caption{Zero-shot generalization and VRSBench comparison with remote-sensing-specific MLLMs.}
    \label{fig:generalization_and_rsvlm}
\end{figure*}

\paragraph{Zero-shot generalization.}
Figures~\ref{fig:hfrsvqa_generalization} and \ref{fig:rsvqahr_generalization} show that FreqRoute achieves 52.4\% on HF-RS-VQA and 59.9\% on RSVQA-HR, respectively. It outperforms MixLoRA by 2.7 and 2.3 percentage points, LoRA by 5.5 and 4.0 points, and Base by 10.6 and 6.2 points. These results indicate consistent cross-dataset transfer.

\paragraph{Comparison with remote-sensing-specific models.}
Figure~\ref{fig:rsvlm_comparison} compares FreqRoute-8B with GeoLLaVA-8K \cite{wang2025geollava}, VHM \cite{pang2024vhm}, RS-EoT \cite{shao2025asking}, and RSThinker \cite{liu2025rsthinker} on VRSBench. FreqRoute reaches 79.70\%, exceeding RSThinker, the strongest specialized model, by 21.81 percentage points. Given their different backbones, pretraining data, and training procedures, the comparison reflects overall system performance on a common benchmark.

\subsection{Ablation and Parameter Analysis}

\begin{table}[t]
\centering
\setlength{\tabcolsep}{4pt}
\small
\begin{tabular}{
    @{}
    >{\raggedright\arraybackslash}p{0.54\columnwidth}
    >{\centering\arraybackslash}p{0.19\columnwidth}
    >{\centering\arraybackslash}p{0.19\columnwidth}
    @{}
}
\toprule
Variant & Overall & $\Delta$ \\
\midrule
FreqRoute                  & \textbf{79.70} & $--$ \\
Identity layer scaling     & 78.21 & $-1.49$ \\
Uniform expert routing     & 76.38 & $-3.32$ \\
Spatial-only expert inputs & 74.93 & $-4.77$ \\
\bottomrule
\end{tabular}
\caption{Ablation on VRSBench-VQA with Qwen3-VL-8B. \(\Delta\) is relative to the full model.}
\label{tab:freqroute_ablation}
\end{table}

\begin{table}[t]
\centering
\setlength{\tabcolsep}{2.7pt}
\small
\begin{tabular*}{\columnwidth}{
    @{\extracolsep{\fill}}
    lccc
    @{}
}
\toprule
Method & Key setting & \shortstack{Effective\\trainable (M)} & Ratio (\%) \\
\midrule
LoRA      & $r=32$                  & 21.23 & 0.242 \\
DoRA      & $r=32$                  & 21.45 & 0.245 \\
GraLoRA   & $r=32,\ k=2$            & 21.23 & 0.242 \\
RandLoRA  & $r=32$                  & 21.45 & 0.245 \\
MixLoRA   & $r=32,\ E=32$           & 21.23 & 0.242 \\
FreqRoute & $r_{\mathrm{total}}=32$ & 21.82 & 0.249 \\
\bottomrule
\end{tabular*}
\caption{Effective trainable parameters on Qwen3-VL-8B. All methods adapt a total of 108 $Q$, $K$, and $V$ projections across 36 decoder layers.}
\label{tab:parameter_comparison}
\end{table}

Table~\ref{tab:freqroute_ablation} evaluates the three core components of FreqRoute. Each ablation changes only the named component. The Spatial-only variant retains three independently parameterized visual experts and the same total visual rank. It feeds the Original representation to all three experts and preserves token-wise routing and layer scaling. Replacing frequency-specific inputs causes the largest drop from 79.70\% to 74.93\%. This result supports the contribution of frequency-specific representations under matched branch capacity. Uniform routing reduces accuracy to 76.38\%, showing the value of learned expert fusion. Setting layer scaling to identity gives 78.21\%, indicating a further contribution of 1.49 points. These results show complementary contributions from frequency-specific experts, token-wise routing, and layer scaling.

Table~\ref{tab:parameter_comparison} compares the effective trainable parameters. With \texttt{used\_scored\_weight=false}, MixLoRA marks 481.30M router parameters as trainable, although they receive no gradients. Excluding them gives an effective count of 21.23M. FreqRoute uses 21.82M parameters, accounting for 0.249\% of Qwen3-VL-8B and only 2.8\% more than LoRA. It improves over LoRA by 3.52, 5.5, and 4.0 points on VRSBench, HF-RS-VQA, and RSVQA-HR, respectively. These results show consistent gains with limited parameter overhead.

\subsection{Mechanism Analysis}

\begin{figure}[t]
\centering
\includegraphics[width=0.495\columnwidth]{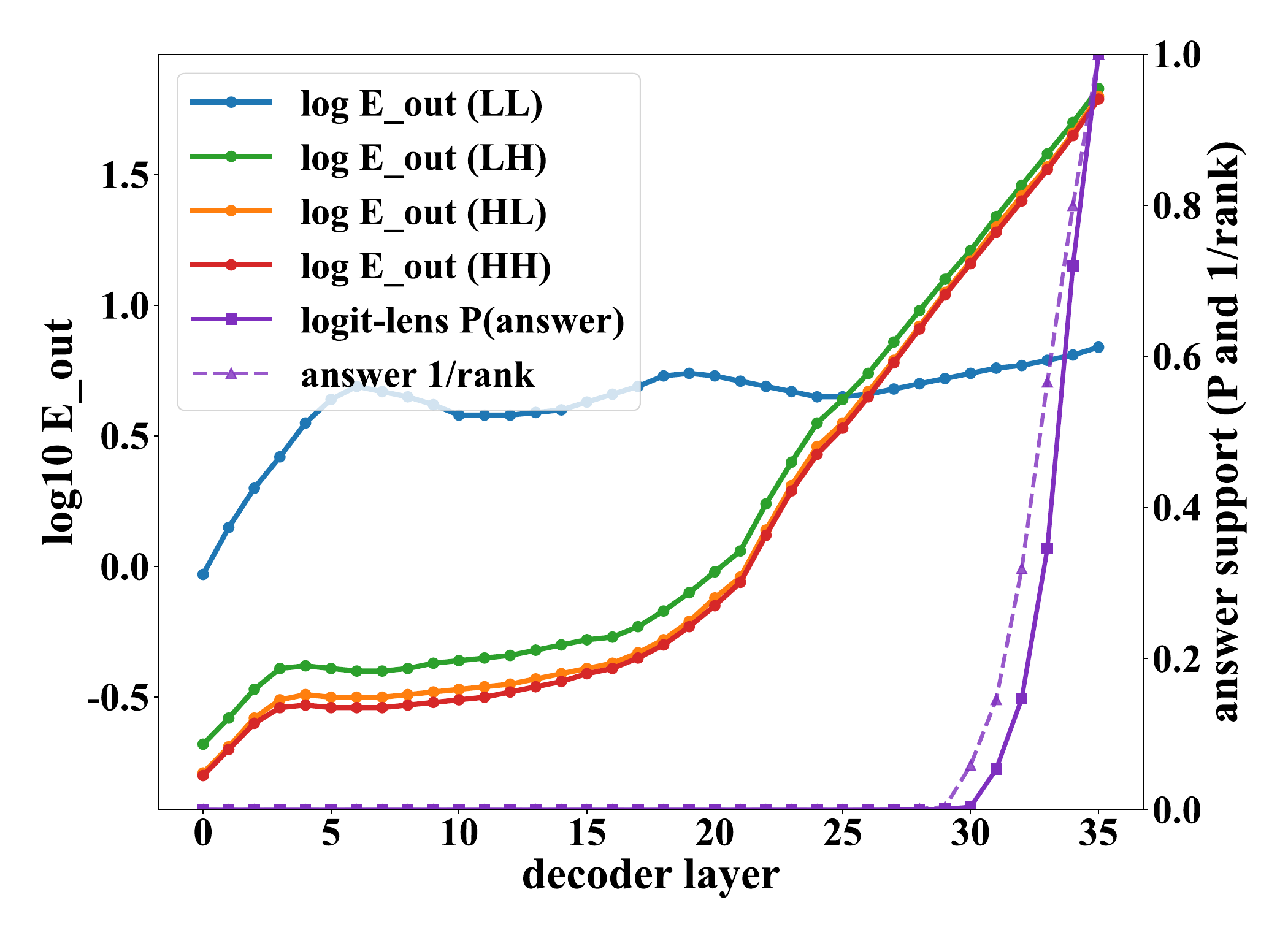}
\hfill
\includegraphics[width=0.495\columnwidth]{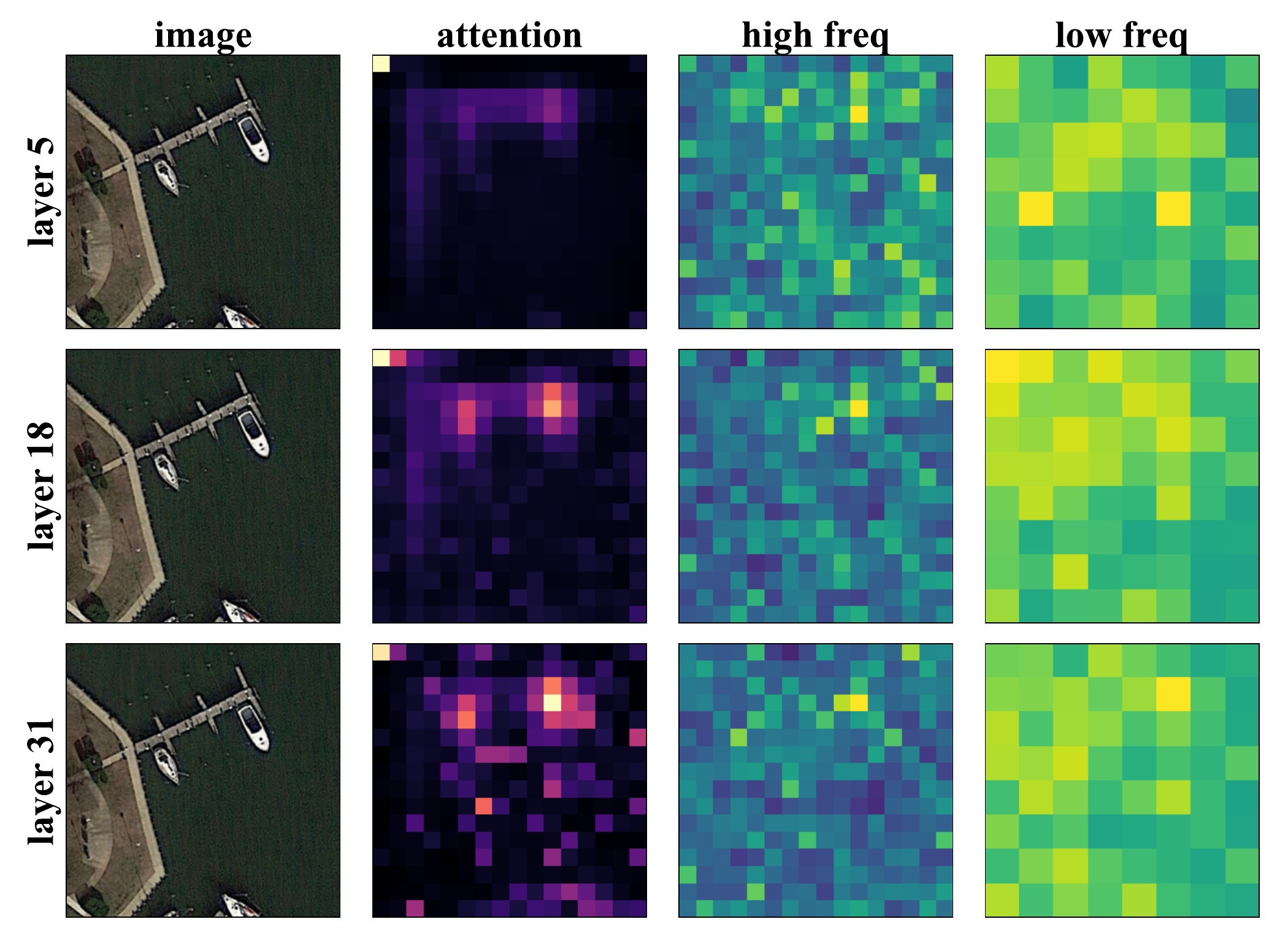}
\caption{FreqRoute on the ship-counting case. Left: layerwise subband energy and answer support. Right: answer attention and spatial frequency responses at layers 5, 18, and 31.}
\label{fig:freqroute_mechanism}
\end{figure}

Figure~\ref{fig:freqroute_mechanism} visualizes the layerwise frequency evolution and spatial responses for the case analyzed in Section~\ref{sec:problem_analysis}. The LL energy rises in early layers and then stabilizes. The three detail bands begin to increase around layer~21, and answer support emerges in the final layers. Early attention emphasizes the pier and surrounding structures. Layers 18 and 31 show stronger responses around both ships. High-frequency maps retain localized responses around the ships and nearby boundaries. Low-frequency maps preserve broader structural context. These case-level observations are consistent with the intended organization of complementary visual cues.

\section{Conclusion}
\label{sec:conclusion}

This paper presented FreqRoute, a frequency-guided parameter-efficient fine-tuning method that separates textual and visual adaptation, routes Spatial, Low, and High experts at each visual position, and scales the fused residual across samples and layers. Across three Qwen3-VL scales, FreqRoute improves VRSBench accuracy over the strongest competing PEFT method by 2.65 to 2.85 percentage points and achieves the best zero-shot results among the compared adaptation methods on HF-RS-VQA and RSVQA-HR. A system-level VRSBench comparison places FreqRoute-8B above the evaluated remote-sensing-specific MLLMs while adapting only 0.249\% of the backbone parameters. Ablations support all three components, and the case-level analysis is consistent with the intended organization of frequency and spatial cues.

\section*{Acknowledgments}
This research was funded by the Laboratory Research Fund of the National Key Laboratory of Space Target Awareness, Space Engineering University, under Grant STA2025ZCA0102.

\bibliography{aaai2027}

@article{weng2025vision,
  title={Vision-language modeling meets remote sensing: Models, datasets, and perspectives},
  author={Weng, Xingxing and Pang, Chao and Xia, Gui-Song},
  journal={IEEE Geoscience and Remote Sensing Magazine},
  year={2025},
  publisher={IEEE}
}

@inproceedings{zhu2025skysense,
  title={Skysense-o: Towards open-world remote sensing interpretation with vision-centric visual-language modeling},
  author={Zhu, Qi and Lao, Jiangwei and Ji, Deyi and Luo, Junwei and Wu, Kang and Zhang, Yingying and Ru, Lixiang and Wang, Jian and Chen, Jingdong and Yang, Ming and others},
  booktitle={Proceedings of the IEEE/CVF Conference on Computer Vision and Pattern Recognition},
  pages={14733--14744},
  year={2025}
}

@inproceedings{danish2025geobench,
  title={Geobench-vlm: Benchmarking vision-language models for geospatial tasks},
  author={Danish, Muhammad and Munir, Muhammad Akhtar and Shah, Syed Roshaan Ali and Kuckreja, Kartik and Khan, Fahad Shahbaz and Fraccaro, Paolo and Lacoste, Alexandre and Khan, Salman},
  booktitle={Proceedings of the IEEE/CVF International Conference on Computer Vision},
  pages={7132--7142},
  year={2025}
}

@article{xu2026earthspatialbench,
  title={EarthSpatialBench: Benchmarking Spatial Reasoning Capabilities of Multimodal LLMs on Earth Imagery},
  author={Xu, Zelin and Zhang, Yupu and Adhikari, Saugat and Islam, Saiful and Xiao, Tingsong and Liu, Zibo and Chen, Shigang and Yan, Da and Jiang, Zhe},
  journal={arXiv preprint arXiv:2602.15918},
  year={2026}
}

@article{li2020object,
  title={Object detection in optical remote sensing images: A survey and a new benchmark},
  author={Li, Ke and Wan, Gang and Cheng, Gong and Meng, Liqiu and Han, Junwei},
  journal={ISPRS journal of photogrammetry and remote sensing},
  volume={159},
  pages={296--307},
  year={2020},
  publisher={Elsevier}
}

@article{huang2024deep,
  author  = {Liwei Huang and Bitao Jiang and Shouye Lv and Yanbo Liu and Ying Fu},
  title   = {Deep-Learning-Based Semantic Segmentation of Remote Sensing Images: A Survey},
  journal = {IEEE Journal of Selected Topics in Applied Earth Observations and Remote Sensing},
  year    = {2024},
  volume  = {17},
  pages   = {8370--8396},
  doi     = {10.1109/JSTARS.2023.3335891}
}

@article{zhang2025ctxmim,
  title={CtxMIM: Context-enhanced masked image modeling for remote sensing image understanding},
  author={Zhang, Mingming and Liu, Qingjie and Wang, Yunhong},
  journal={ACM Transactions on Multimedia Computing, Communications and Applications},
  volume={21},
  number={12},
  pages={1--22},
  year={2025},
  publisher={ACM New York, NY}
}

@inproceedings{burges2025interactive,
  author    = {Marvin Burges and Sebastian Zambanini and Robert Sablatnig},
  title     = {Interactive Object Detection for Tiny Objects in Large Remotely Sensed Images},
  booktitle = {Proceedings of the IEEE/CVF Winter Conference on Applications of Computer Vision},
  pages     = {4704--4713},
  year      = {2025},
  doi       = {10.1109/WACV61041.2025.00461}
}

@inproceedings{liu2026zoomearth,
  title={Zoomearth: Active perception for ultra-high-resolution geospatial vision-language tasks},
  author={Liu, Ruixun and Fu, Bowen and Song, Jiayi and Li, Kaiyu and Li, Wanchen and Xue, Lanxuan and Qiao, Hui and Zhang, Weizhan and Meng, Deyu and Cao, Xiangyong},
  booktitle={Proceedings of the IEEE/CVF Conference on Computer Vision and Pattern Recognition},
  pages={34877--34888},
  year={2026}
}

@inproceedings{zhang2026geovis,
  title={Geovis: Geospatially rewarded visual search for remote sensing visual grounding},
  author={Zhang, Peirong and Zhang, Yidan and Xu, Luxiao and Lin, Jinliang and Guo, Zonghao and Wang, Fengxiang and Yang, Xue and Wei, Kaiwen and Wang, Lei},
  booktitle={Proceedings of the IEEE/CVF Conference on Computer Vision and Pattern Recognition},
  pages={14335--14345},
  year={2026}
}

@article{zhang2025parameter,
  title={Parameter-efficient fine-tuning for foundation models},
  author={Zhang, Dan and Feng, Tao and Xue, Lilong and Wang, Yuandong and Dong, Yuxiao and Tang, Jie},
  journal={arXiv preprint arXiv:2501.13787},
  year={2025}
}

@inproceedings{hu2022lora,
  title={LoRA: Low-Rank Adaptation of Large Language Models},
  author={Edward J Hu and Yelong Shen and Phillip Wallis and Zeyuan Allen-Zhu and Yuanzhi Li and Shean Wang and Lu Wang and Weizhu Chen},
  booktitle={International Conference on Learning Representations},
  year={2022},
  url={https://openreview.net/forum?id=nZeVKeeFYf9}
}

@article{wei2025moka,
  title={Moka: Multimodal low-rank adaptation for mllms},
  author={Wei, Yake and Miao, Yu and Zhou, Dongzhan and Hu, Di},
  journal={Advances in Neural Information Processing Systems},
  volume={38},
  pages={137470--137492},
  year={2025}
}

@article{wang2024rsadapter,
  title={Rsadapter: Adapting multimodal models for remote sensing visual question answering},
  author={Wang, Yuduo and Ghamisi, Pedram},
  journal={IEEE Transactions on Geoscience and Remote Sensing},
  volume={62},
  pages={1--13},
  year={2024},
  publisher={IEEE}
}

@article{he2024pers,
  title={Pers: Parameter-efficient multimodal transfer learning for remote sensing visual question answering},
  author={He, Jinlong and Liu, Gang and Li, Pengfei and Su, Xiaonan and Jiang, Wenhua and Zhang, Dongze and Zhong, Shenjun},
  journal={IEEE Journal of Selected Topics in Applied Earth Observations and Remote Sensing},
  volume={17},
  pages={14823--14835},
  year={2024},
  publisher={IEEE}
}

@inproceedings{qu2024introducing,
  title={Introducing routing functions to vision-language parameter-efficient fine-tuning with low-rank bottlenecks},
  author={Qu, Tingyu and Tuytelaars, Tinne and Moens, Marie-Francine},
  booktitle={European Conference on Computer Vision},
  pages={291--308},
  year={2024},
  organization={Springer}
}

@article{zhang2025xpfa,
  title={Frequency domain transfer learning for remote sensing visual question answering},
  author={Zhang, Ze and Zhao, Enyuan and Wan, Ziyi and Liang, Xinyue and Ye, Min and Nie, Jie and Huang, Lei},
  journal={Expert Systems with Applications},
  volume={291},
  pages={128395},
  year={2025},
  publisher={Elsevier}
}

@inproceedings{wang-etal-2025-leo,
    title = "LEO-MINI: An Efficient Multimodal Large Language Model using Conditional Token Reduction and Mixture of Multi-Modal Experts",
    author = "Wang, Yimu  and
      Azadani, Mozhgan Nasr  and
      Sedwards, Sean  and
      Czarnecki, Krzysztof",
    editor = "Christodoulopoulos, Christos  and
      Chakraborty, Tanmoy  and
      Rose, Carolyn  and
      Peng, Violet",
    booktitle = "Proceedings of the 2025 Conference on Empirical Methods in Natural Language Processing",
    month = nov,
    year = "2025",
    address = "Suzhou, China",
    publisher = "Association for Computational Linguistics",
    url = "https://aclanthology.org/2025.emnlp-main.368/",
    doi = "10.18653/v1/2025.emnlp-main.368",
    pages = "7246--7261",
    ISBN = "979-8-89176-332-6"
}

@inproceedings{ge2025dynamic,
  title     = {Dynamic Mixture of Curriculum LoRA Experts for Continual Multimodal Instruction Tuning},
  author    = {Chendi Ge and Xin Wang and Zeyang Zhang and Hong Chen and Jiapei Fan and Longtao Huang and Hui Xue and Wenwu Zhu},
  booktitle = {Proceedings of the 42nd International Conference on Machine Learning},
  series    = {ICML '25},
  year      = {2025},
  publisher = {PMLR}
}

@misc{fan2025uae,
      title={The Prism Hypothesis: Harmonizing Semantic and Pixel Representations via Unified Autoencoding}, 
      author={Weichen Fan and Haiwen Diao and Quan Wang and Dahua Lin and Ziwei Liu},
      year={2025},
      eprint={2512.19693},
      archivePrefix={arXiv},
      primaryClass={cs.CV},
      url={https://arxiv.org/abs/2512.19693}, 
}

@article{zhang2025wavelet,
  title={Wavelet-Guided Dual-Frequency Encoding for Remote Sensing Change Detection},
  author={Zhang, Xiaoyang and Fan, Guodong and Chen, Guang-Yong and Hua, Zhen and Li, Jinjiang and Gan, Min and Chen, CL},
  journal={arXiv preprint arXiv:2508.05271},
  year={2025}
}

@article{zhang2026frequency,
  title={Frequency-aware vision-language multimodality generalization network for remote sensing image classification},
  author={Zhang, Junjie and Zhao, Feng and Liu, Hanqiang and Yu, Jun},
  journal={Proceedings of the AAAI Conference on Artificial Intelligence},
  volume={40},
  number={15},
  pages={12564--12572},
  year={2026}
}

@article{kuckreja2023geochat,
  title={GeoChat: Grounded Large Vision-Language Model for Remote Sensing},
  author={Kuckreja, Kartik and Danish, Muhammad S. and Naseer, Muzammal and Das, Abhijit and Khan, Salman and Khan, Fahad S.},
  journal={The IEEE/CVF Conference on Computer Vision and Pattern Recognition},
  year={2024}
}

@article{li2024vrsbench,
  title={Vrsbench: A versatile vision-language benchmark dataset for remote sensing image understanding},
  author={Li, Xiang and Ding, Jian and Elhoseiny, Mohamed},
  journal={Advances in Neural Information Processing Systems},
  volume={37},
  pages={3229--3242},
  year={2024}
}

@article{lobry2020rsvqa,
  title={RSVQA: Visual question answering for remote sensing data},
  author={Lobry, Sylvain and Marcos, Diego and Murray, Jesse and Tuia, Devis},
  journal={IEEE Transactions on Geoscience and Remote Sensing},
  volume={58},
  number={12},
  pages={8555--8566},
  year={2020},
  publisher={IEEE}
}

@inproceedings{liu2024dora,
  title={DoRA: Weight-Decomposed Low-Rank Adaptation},
  author={Liu, Shih-Yang and Wang, Chien-Yi and Yin, Hongxu and
  Molchanov, Pavlo and Wang, Yu-Chiang Frank and Cheng, Kwang-Ting and Chen, Min-Hung},
  booktitle={Proceedings of the 41st International Conference on Machine Learning},
  pages={32100--32121},
  year={2024},
  volume={235},
  series={Proceedings of Machine Learning Research},
  publisher={PMLR},
  url={https://proceedings.mlr.press/v235/liu24bn.html}
}

@inproceedings{shen2024multimodal,
  title={Multimodal Instruction Tuning with Conditional Mixture of LoRA},
  author={Shen, Ying and Xu, Zhiyang and Wang, Qifan and Cheng, Yu and Yin, Wenpeng and Huang, Lifu},
  booktitle={Proceedings of the 62nd Annual Meeting of the Association for Computational Linguistics (Volume 1: Long Papers)},
  month=aug,
  year={2024},
  address={Bangkok, Thailand},
  publisher={Association for Computational Linguistics},
  pages={637--648},
  doi={10.18653/v1/2024.acl-long.38},
  url={https://aclanthology.org/2024.acl-long.38/}
}

@inproceedings{wavevit2022,
  title={Wave-ViT: Unifying Wavelet and Transformers for Visual Representation Learning},
  author={Yao, Ting and Pan, Yingwei and Li, Yehao and Ngo, Chong-Wah and Mei, Tao},
  booktitle={Proceedings of the European conference on computer vision (ECCV)},
  year={2022},
}

@inproceedings{gao2024fourierft,
  author={Ziqi Gao and Qichao Wang and Aochuan Chen and Zijing Liu and Bingzhe Wu and Liang Chen and Jia Li},
  title={Parameter-Efficient Fine-Tuning with Discrete Fourier Transform},
  booktitle={Forty-first International Conference on Machine Learning, {ICML} 2024, Vienna, Austria, July 21-27, 2024},
  year={2024},
}

@article{hu2026earthadapter,
  title={Earth-Adapter: Bridge the Geospatial Domain Gaps with a Frequency-Guided Mixture of Adapters},
  author={Hu, Xiaoxing and Gong, Ziyang and Wang, Yupei and Jia, Yuru and Lin, Fei and Gao, Dexiang and An, Ke and Han, Jianhong and Sun, Zhuoran and Luo, Gen and Yang, Xue},
  journal={Proceedings of the {AAAI} Conference on Artificial Intelligence},
  volume ={40},
  number={6},
  pages={4941--4949},
  year={2026},
  month=mar,
  doi={10.1609/aaai.v40i6.42498},
  url={https://ojs.aaai.org/index.php/AAAI/article/view/42498}
}

@article{Qwen3-VL,
      title={Qwen3-VL Technical Report}, 
      author={Shuai Bai and Yuxuan Cai and Ruizhe Chen and Keqin Chen and Xionghui Chen and Zesen Cheng and Lianghao Deng and Wei Ding and Chang Gao and Chunjiang Ge and Wenbin Ge and Zhifang Guo and Qidong Huang and Jie Huang and Fei Huang and Binyuan Hui and Shutong Jiang and Zhaohai Li and Mingsheng Li and Mei Li and Kaixin Li and Zicheng Lin and Junyang Lin and Xuejing Liu and Jiawei Liu and Chenglong Liu and Yang Liu and Dayiheng Liu and Shixuan Liu and Dunjie Lu and Ruilin Luo and Chenxu Lv and Rui Men and Lingchen Meng and Xuancheng Ren and Xingzhang Ren and Sibo Song and Yuchong Sun and Jun Tang and Jianhong Tu and Jianqiang Wan and Peng Wang and Pengfei Wang and Qiuyue Wang and Yuxuan Wang and Tianbao Xie and Yiheng Xu and Haiyang Xu and Jin Xu and Zhibo Yang and Mingkun Yang and Jianxin Yang and An Yang and Bowen Yu and Fei Zhang and Hang Zhang and Xi Zhang and Bo Zheng and Humen Zhong and Jingren Zhou and Fan Zhou and Jing Zhou and Yuanzhi Zhu and Ke Zhu},
	  journal={arXiv preprint arXiv:2511.21631},
      year={2025}
}

@article{belrose2023eliciting,
  title={Eliciting latent predictions from transformers with the tuned lens},
  author={Belrose, Nora and Ostrovsky, Igor and McKinney, Lev and Furman, Zach and Smith, Logan and Halawi, Danny and Biderman, Stella and Steinhardt, Jacob},
  journal={arXiv preprint arXiv:2303.08112},
  year={2023}
}

@inproceedings{jung2025gralora,
 author = {Jung, Yeonjoon and Ahn, Daehyun and Kim, Hyungjun and Kim, Taesu and Park, Eunhyeok},
 booktitle = {Advances in Neural Information Processing Systems},
 editor = {D. Belgrave and C. Zhang and H. Lin and R. Pascanu and P. Koniusz and M. Ghassemi and N. Chen},
 pages = {95822--95845},
 publisher = {Curran Associates, Inc.},
 title = {GraLoRA: Granular Low-Rank Adaptation for Parameter-Efficient Fine-Tuning},
 url = {https://proceedings.neurips.cc/paper_files/paper/2025/file/89f8c6687c4adafe4d500444cd3db39a-Paper-Conference.pdf},
 volume = {38},
 year = {2025}
}

@article{albert2025randlora,
  title={Randlora: Full-rank parameter-efficient fine-tuning of large models},
  author={Albert, Paul and Zhang, Frederic Z and Saratchandran, Hemanth and Rodriguez-Opazo, Cristian and Hengel, Anton van den and Abbasnejad, Ehsan},
  journal={arXiv preprint arXiv:2502.00987},
  year={2025}
}

@article{wang2025geollava,
  title={Geollava-8k: Scaling remote-sensing multimodal large language models to 8k resolution},
  author={Wang, Fengxiang and Chen, Mingshuo and Li, Yueying and Wang, Di and Wang, Haotian and Guo, Zonghao and Wang, Zefan and Boqi, Shan and Lan, Long and Wang, Yulin and others},
  journal={Advances in Neural Information Processing Systems},
  volume={38},
  pages={159185--159218},
  year={2025}
}

@article{pang2024vhm,
  title={Vhm: Versatile and honest vision language model for remote sensing image analysis},
  author={Pang, Chao and Weng, Xingxing and Wu, Jiang and Li, Jiayu and Liu, Yi and Sun, Jiaxing and Li, Weijia and Wang, Shuai and Feng, Litong and Xia, Gui-Song and others},
  journal={arXiv preprint arXiv:2403.20213},
  year={2024}
}

@article{shao2025asking,
  title={Asking like Socrates: Socrates helps VLMs understand remote sensing images},
  author={Shao, Run and Li, Ziyu and Zhang, Zhaoyang and Xu, Linrui and He, Xinran and Yuan, Hongyuan and He, Bolei and Dai, Yongxing and Yan, Yiming and Chen, Yijun and others},
  journal={arXiv preprint arXiv:2511.22396},
  year={2025}
}

@misc{liu2025rsthinker,
      title={Towards Faithful Reasoning in Remote Sensing: A Perceptually-Grounded GeoSpatial Chain-of-Thought for Vision-Language Models}, 
      author={Jiaqi Liu and Lang Sun and Ronghao Fu and Bo Yang},
      year={2025},
      eprint={2509.22221},
      archivePrefix={arXiv},
      primaryClass={cs.CV},
      url={https://arxiv.org/abs/2509.22221}, 
}

@article{li2025safe,
  title={{SAFE}: Self-Adjustment Federated Learning Framework for Remote Sensing Collaborative Perception},
  author={Li, Xiaohe and Wu, Haohua and Li, Jiahao and Fan, Zide and Zhang, Kaixin and Li, Xinming and Ge, Yunping and Zhao, Xinyu},
  journal={IEEE Transactions on Geoscience and Remote Sensing},
  volume={63},
  pages={1--20},
  year={2025},
  doi={10.1109/TGRS.2025.3623125}
}

@article{xu2026lever,
  title={Lever Can Move the Earth: Toward Adaptive Semantic Capacity Balance for Image-Text Retrieval},
  author={Xu, Junhao and Liu, Zheng and Zhang, Mengqi and Dong, Guangyuan and Chen, Zhumin},
  journal={IEEE Transactions on Multimedia},
  year={2026},
  volume={28},
  pages={13369--13383},
  doi={10.1109/TMM.2026.3723619}
}

@article{dong2026rebalanceretrieveclosedloopsemantic,
  title={Rebalance to Retrieve: Closed-Loop Semantic Supplementation for Image-Text Matching},
  author={Dong, Guangyuan and Su, Xuanbo and Luo, Yufei and Jing, Haodong and Lin, Jiaye and Hou, Yuchao and Zhang, Rongchao and Liu, Jiaxin and Fang, Jiayu and Zeng, Yangchen and Lin, Xiaojian and Chen, Shuang and Tian, Zhen and Luo, Jiachen},
  journal={arXiv preprint arXiv:2612.04324},
  year={2026}
}

\end{document}